\documentclass[letterpaper,10pt,conference]{ieeeconf}
\IEEEoverridecommandlockouts
\usepackage{amsmath,amsfonts,amssymb}
\usepackage{array}
\usepackage{booktabs}
\usepackage{multirow}
\usepackage{textcomp}
\usepackage{stfloats}
\usepackage{url}
\usepackage{graphicx}
\usepackage{overpic}
\graphicspath{{./}}
\usepackage{cite}
\usepackage{xcolor}
\usepackage{bm}
\usepackage[hidelinks]{hyperref}

\definecolor{placeholderblue}{RGB}{36,92,155}
\definecolor{revisionorange}{RGB}{165,73,0}

\begin{document}

\pagestyle{empty}

\title{\LARGE\bfseries Motion2Force: Motion-Conditioned Interaction-Force Augmentation for Humanoid Whole-Body Control}

\author{Dixuan~Jiang, Weitao~Zhang, Gangyang~Li, Xueyang~Feng, Yunsong~Zhang,\\
Yuanyuan~Li, Yu~Wang, Zhongyuan~Wang, Shiwu~Zhang, Wei~Gao, and Shaqi~Luo%
\thanks{This work was supported in part by the Key Science \& Technology Project of Anhui Province (202523j08050001), in part by the Major Project of Anhui Province's Science and Technology Innovation Breakthrough Plan (202423h08050003), and in part by the Fundamental Research Funds for the Central Universities with grant No. YD2090002019. (Corresponding authors: Wei Gao; Shaqi~Luo.)}%
\thanks{Dixuan Jiang, Yu Wang, Shiwu Zhang, and Wei Gao are with the Institute of Humanoid Robots, Department of Precision Machinery and Precision Instrumentation, University of Science and Technology of China, Hefei, Anhui 230026, China. 
{\tt\footnotesize weigao@ustc.edu.cn}}%
\thanks{Weitao Zhang, Gangyang Li, Yunsong Zhang, Yuanyuan Li, Shaqi Luo, and Zhongyuan Wang are with the Beijing Academy of Artificial Intelligence, Beijing 100084, China .
{\tt\footnotesize luoshaqi@cqu.edu.cn}}%
\thanks{Xueyang Feng is with Gaoling School of Artificial Intelligence, Renmin University of China, Beijing 100872, China. 
}%
}


\makeatletter
\newcommand{\firstpageteaser}{%
  \begin{minipage}{\textwidth}
  \centering
  \includegraphics[width=\textwidth]{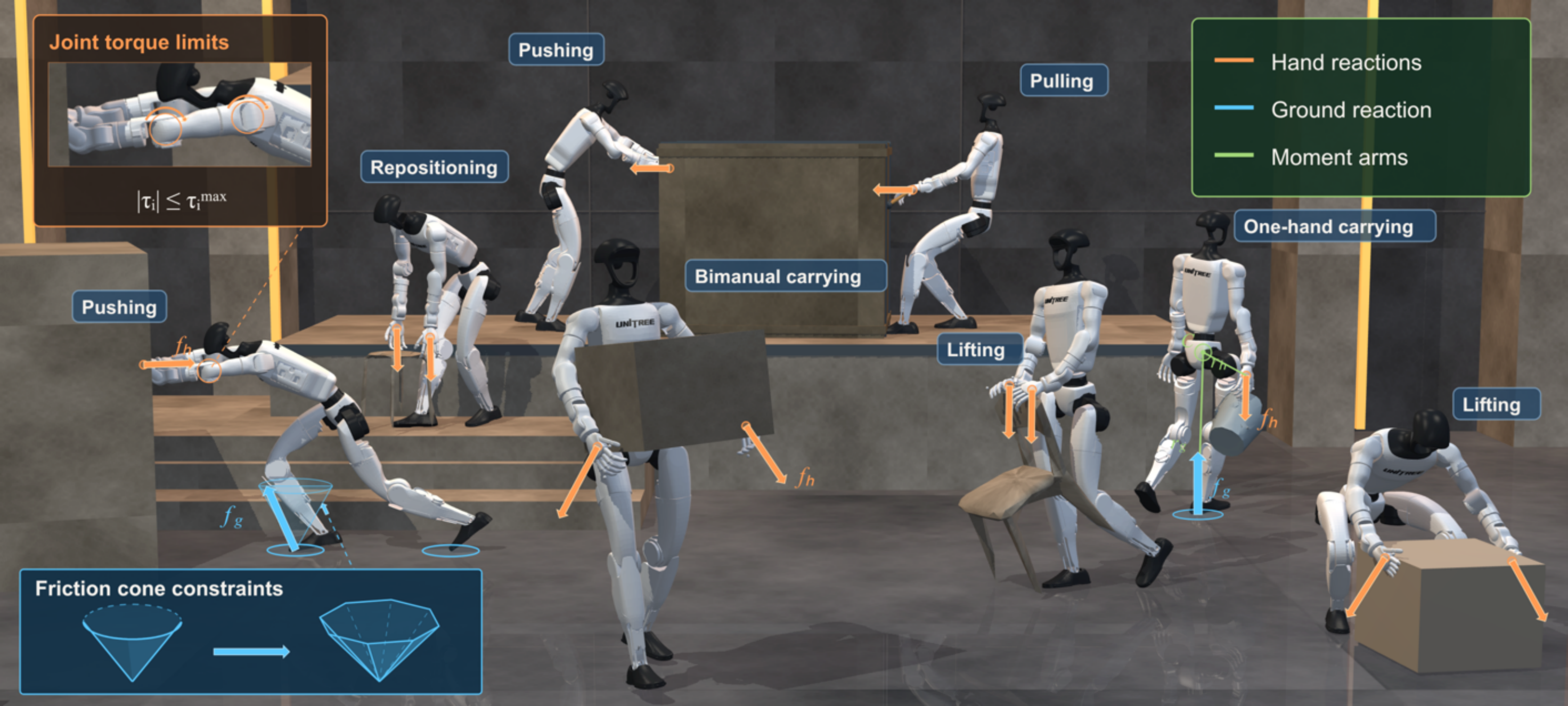}
  \def\@captype{figure}%
  \caption{Whole-body force analysis for pushing, pulling, and carrying. Orange and blue arrows denote hand interaction forces and ground reactions, respectively; green lines indicate moment arms. Insets illustrate joint-torque limits and foot friction-cone constraints.}
  \label{fig:teaser}
  \end{minipage}\par\vspace{6pt}}
\makeatother
\IEEEaftertitletext{\firstpageteaser}

\maketitle
\thispagestyle{empty}

\begin{abstract}
Humanoid robots can imitate complex whole-body motions from kinematic demonstrations, but these demonstrations typically lack interaction-force information, making it difficult to construct diverse training loads compatible with a given motion. Random-force augmentation may introduce loads inconsistent with motion dynamics, whereas explicit-object training typically requires task-specific scene models. We propose a motion-conditioned load-augmentation method that provides interaction forces for existing motion demonstrations without explicitly modeling manipulated objects. The method combines centroidal linear and angular momentum balance, foot-support constraints, and arm interaction-torque budgets to construct phase-dependent feasible sets of bimanual hand forces for both static and dynamic motions. Temporally coupled sampling generates diverse force trajectories with bounded changes between successive time steps, which are paired with reference motions by phase for imitation training. To assess the utility of the generated data, we compare force distributions with those from object-contact simulations and evaluate policies trained within an existing motion-imitation framework through sim-to-sim tests and zero-shot hardware deployment. In simulation, each task policy succeeds in all 20 trials at every tested load while tracking reference motions, whereas motion-only and random-force baselines fail under several tested conditions. On a 35-kg Unitree G1 humanoid robot, a single policy per task supports pushing loads of 57--130~kg, pulling loads of 73--168~kg, carrying a 4 kg box bimanually, and holding loads up to 10~kg with both hands, while maintaining walking and reference-motion tracking.
\end{abstract}


\section{Introduction}
Reinforcement learning from motion-capture (mocap) demonstrations has enabled humanoid robots to reproduce diverse whole-body skills, including walking, running, jumping, and dancing~\cite{ref:exbody2,ref:gmt,ref:humanoid-mimic}. These advances also support whole-body teleoperation and visuomotor manipulation~\cite{ref:twist2,ref:bifrostumi}. However, extending motion imitation to physical interaction tasks, such as pushing, pulling, carrying, and walking with hand-held objects, remains challenging, as these tasks require coordinating reference-motion tracking with sustained hand contact and external loads.

Kinematic demonstrations~\cite{ref:lafan1,ref:amass,ref:bones-seed} describe body motion but typically omit the associated interaction forces, posing two challenges for load construction. First, interaction loads are not uniquely determined by a reference motion: the same motion may be compatible with different loading conditions. Second, hand forces and ground reactions are coupled through whole-body momentum balance and constrained by the robot's support and actuation capabilities. For example, strongly forward-leaning pushing motions may require hand reactions to supplement foot support. Suitable training loads must therefore reflect both reference-motion demands and the robot's physical constraints.

External-force augmentation and force-adaptive control improve robustness during whole-body interaction~\cite{ref:twist,ref:falcon,ref:thor}, with torque-aware curricula accounting for actuation limits~\cite{ref:falcon}. Randomly sampled loads may violate the momentum, support, or actuation constraints of a prescribed reference motion, rendering it physically infeasible. Measured motion--force demonstrations provide direct interaction experience~\cite{ref:thorarena}, but their coverage depends on the recorded motions and loading conditions. Kinematic retargeting alone does not determine how these loads should transfer to robots whose morphology and actuation capabilities differ from those of humans.

Although explicit object modeling can provide realistic interaction forces~\cite{ref:resmimic,ref:interreal}, it does not by itself characterize the interaction-load range compatible with a given reference motion and the robot's capabilities. Selecting object masses and contact conditions therefore still requires motion-dependent feasibility analysis. These limitations motivate generating diverse interaction loads compatible with reference motions and robot capabilities, without requiring measured motion--force data or constructing a separate object scene for each motion.

To this end, we propose Motion2Force, a motion-conditioned interaction-force augmentation framework. Its core idea is to augment each kinematic demonstration with diverse force trajectories sampled from hand-force sets constrained by reference-motion dynamics and robot capabilities, as shown in Fig.~\ref{fig:teaser}. At sampled reference states, centroidal linear and angular momentum balance relates bimanual hand forces, ground reactions, and gravity. Combining this relation with foot-support constraints and arm interaction-torque budgets yields phase-dependent and coupled sets of candidate bimanual hand forces. 
The same centroidal relation accommodates static holding and dynamic motion~\cite{ref:centroidal-dynamics}. We generate diverse force trajectories for each reference through temporally coupled sampling, limiting changes in both individual hand forces and their resultant. Pairing each force trajectory with the reference motion by phase yields motion--force training data.

We evaluate the generated data through comparisons with scene-derived resultant-force distributions, simulation experiments, and zero-shot hardware deployment. Comparisons with standard motion imitation, random-force augmentation, and explicit-object training assess the contribution of the generated loads to reference-motion tracking and physical task execution.
The main contributions are:
\begin{itemize}
 \item A reference-conditioned whole-body force analysis that combines centroidal momentum balance, foot support, and arm interaction-torque budgets to construct coupled bimanual hand-force sets at sampled reference states.
 \item A motion--interaction-force augmentation method that generates diverse, temporally coupled force trajectories for each reference and forms motion--force paired training data without explicit manipulated-object models.
 \item Validation of the generated data through scene-derived force statistics, simulation comparisons, and zero-shot hardware deployment, demonstrating reference-motion tracking and physical task execution.
\end{itemize}

%
%
%
%
%
%
%
%
%
%
%

\section{Related Work}
\subsection{Motion Imitation for Whole-Body Control}
Whole-body teleoperation~\cite{ref:omnih2o,ref:humanplus}, controller distillation~\cite{ref:hover}, simulation-to-reality adaptation~\cite{ref:asap}, and adaptive motion tracking~\cite{ref:kungfubot} have broadened humanoid imitation capabilities. These methods provide effective controllers for executing reference motions.

\subsection{Force-Aware Learning and Motion--Force Data}
Force-aware learning improves tracking and stability under external loads~\cite{ref:twist,ref:falcon,ref:thor,ref:portela}. FALCON uses a torque-limit-aware force curriculum~\cite{ref:falcon}, while THOR coordinates body-specific policies and derives a force-adaptive torso objective from quasi-static moment balance~\cite{ref:thor}. Model-based feasibility analysis combines actuation and contact constraints to characterize feasible wrenches~\cite{ref:wrench-feasibility}.

Motion--force datasets provide complementary information: ThorArena records synchronized whole-body motion and bimanual hand forces~\cite{ref:thorarena}, AnDy includes hand-pressure measurements~\cite{ref:andy}, and KIT/MMM contains external-force recordings in selected push-recovery trials~\cite{ref:kit-mmm}.

\subsection{Human--Object Interaction and Loco-Manipulation}
Object-based simulation enables whole-body interaction learning and benchmarking~\cite{ref:humanoidbench,ref:intermimic}. ResMimic and InterReal extend motion imitation to object interaction~\cite{ref:resmimic,ref:interreal}, while interaction-preserving retargeting and collaborative-carrying methods model body--object or human--robot relationships~\cite{ref:omniretarget,ref:cola}. These approaches explicitly represent objects, scenes, or partners.

%
%
%
%
%
%
%
%

\section{Methods}
\label{sec:methods}

\begin{figure*}[t]
  \centering
  \includegraphics[width=\textwidth]{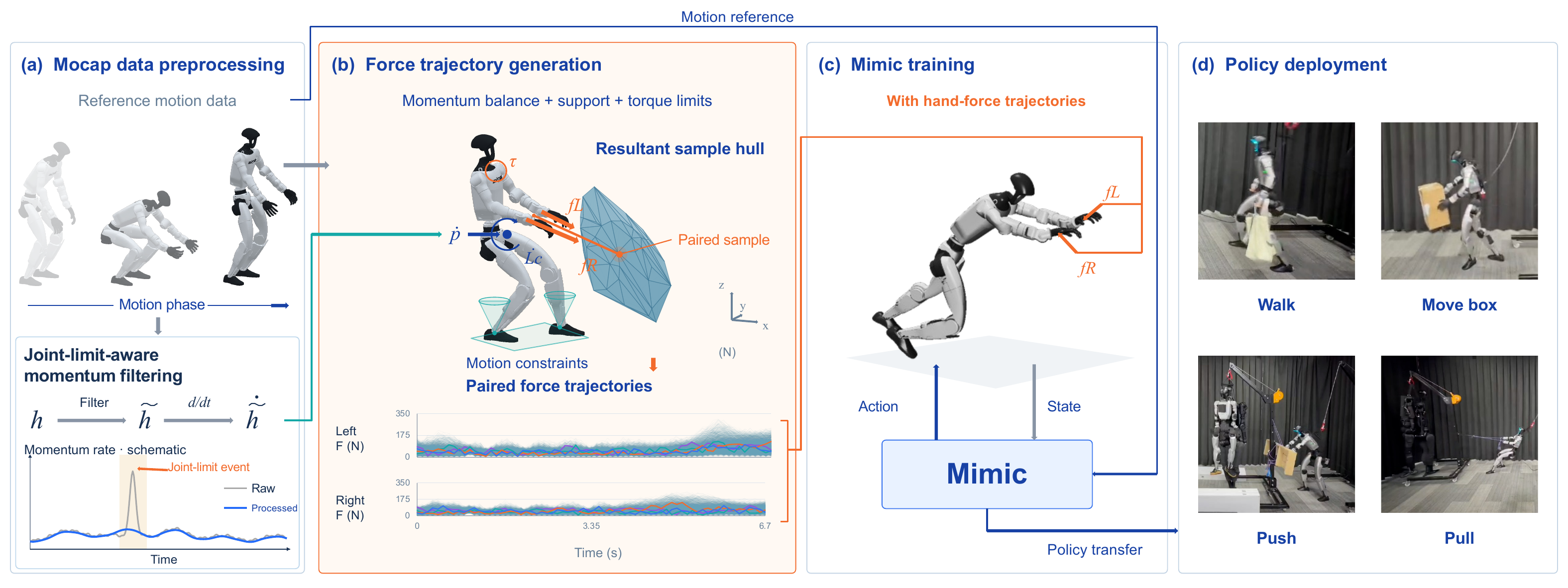}
  \caption{Overview of the Motion2Force pipeline. (a) Motion-capture data retargeting and joint-limit-aware momentum processing. (b) Momentum balance, foot support, and interaction torque budgets constrain paired hand forces. The example hull shows sampled three-dimensional resultant forces, and the trajectory plots show per-hand force magnitudes. (c) Generated force trajectories provide phase-aligned external hand loads during Mimic training. (d) The trained policies are deployed on hardware for Walk, Move box, Push, and Pull.}
  \label{fig:overview}
\end{figure*}

The mocap data used in this work are drawn from LAFAN1~\cite{ref:lafan1}, AMASS~\cite{ref:amass}, and BONES-SEED~\cite{ref:bones-seed}. As shown in Fig.~\ref{fig:overview}, we construct feasible phase-dependent bimanual force sets from retargeted motions using momentum balance, foot-support constraints, and arm interaction-torque budgets, then sample temporally coupled force trajectories for imitation training.

\subsection{Momentum Analysis and Feasible Force Sets}
\label{sec:momentum}

At reference node $t$, we consider ground reaction forces $\bm{f}_{g,i,t}$, hand interaction forces $\bm{f}_{s,t}$, and gravity $m\bm{g}$, where $m$ is the robot mass and $\bm{g}$ is gravitational acceleration. In the subscripts, $g$ denotes ground, $i$ indexes active foot-support points, and $s\in\{L,R\}$ identifies the left or right hand. Each hand transmits a three-dimensional point force from the environment to the robot. The force is expressed in the world frame with $z$ axis pointing upward. The reference motion and robot inertial parameters determine the center of mass $\bm{c}_t$, linear momentum $\bm{p}_t$, and angular momentum $\bm{L}_{c,t}$ about the center of mass. We impose the centroidal momentum balance as~\cite{ref:centroidal-dynamics}
\begin{equation}
\label{eq:momentum-balance}
\begin{aligned}
\dot{\bm{p}}_t
&=\sum_{i=1}^{n_t}\bm{f}_{g,i,t}
+\sum_{s\in\{L,R\}}\bm{f}_{s,t}
+m\bm{g}-\bm{e}_{F,t},\\
\dot{\bm{L}}_{c,t}
&=\sum_{i=1}^{n_t}(\bm{r}_{g,i,t}-\bm{c}_t)
\times\bm{f}_{g,i,t}\\
&\quad+\sum_{s\in\{L,R\}}(\bm{r}_{s,t}-\bm{c}_t)
\times\bm{f}_{s,t}-\bm{e}_{\tau,t}.
\end{aligned}
\end{equation}
Here, $n_t$ is the number of active foot support points, which is set to be four per sole in this paper, and $\bm{r}_{g,i,t}$ and $\bm{r}_{s,t}$ denote the force application points. The balance residuals satisfy $\|\bm{e}_{F,t}\|_\infty\le\epsilon_F$ and $\|\bm{e}_{\tau,t}\|_\infty\le\epsilon_\tau$ to accommodate errors in the estimated momentum rates. Foot contact states and approximate application points are determined from proxy collision geometry.
We then impose unilateral contact, polyhedral friction cones, and bounds on the total normal load at the active support points.

At reference configuration $\bm{q}_t$, the world-frame translational Jacobian $\bm{J}_s(\bm{q}_t)$ contains only the columns corresponding to the joints of arm $s$. We impose the joint-wise bounds as $-\bm{\tau}_s^{\mathrm{bud}}\le\bm{J}_s(\bm{q}_t)^\top\bm{f}_{s,t}\le\bm{\tau}_s^{\mathrm{bud}}$. 
This helps bound the contribution of hand loads.
Near singular configurations, we additionally bound the hand-force norm using a polytope contained in a ball and conservatively propagate the cap to preceding nodes.

Define $\mathcal{M}_t\subseteq\mathbb{R}^6$ as the set of bimanual forces for which the momentum-balance, foot-support, and residual constraints are jointly feasible; and $\mathcal{H}_{s,t}\subseteq\mathbb{R}^3$ as the set of forces satisfying the interaction torque budgets and force caps for hand $s$, then the feasible bimanual force set is
\begin{equation}
\label{eq:feasible-bimanual-set}
\mathcal{F}_t=\mathcal{M}_t\cap
\left(\mathcal{H}_{L,t}\times\mathcal{H}_{R,t}\right).
\end{equation}
With the reference configuration, contact state, and constraint parameters fixed, the constraints define a polyhedron whose projection onto the bimanual hand-force coordinates is convex~\cite{ref:boyd-convex}. This convexity preserves feasibility under convex combinations at the same node and supports the sampling procedure in Sec.~\ref{sec:generation}.

\subsection{Joint Limit Detection and Momentum Correction}
\label{sec:limit-filter}

\begin{figure}[t]
  \centering
  \includegraphics[width=0.95\columnwidth]{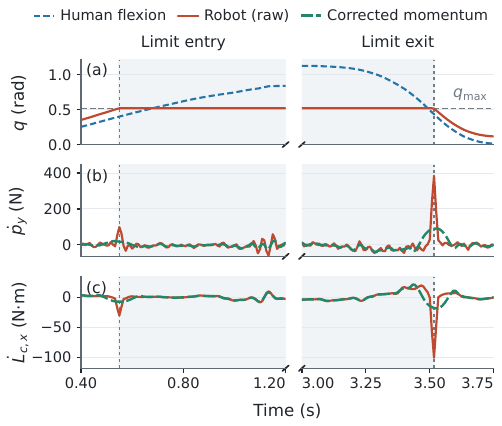}
  \caption{Entering or leaving joint limits can cause spikes in estimated momentum rates.}
  \label{fig:joint-limit-spikes}
\end{figure}

\begin{figure*}[t]
  \centering
  \includegraphics[width=0.9\textwidth]{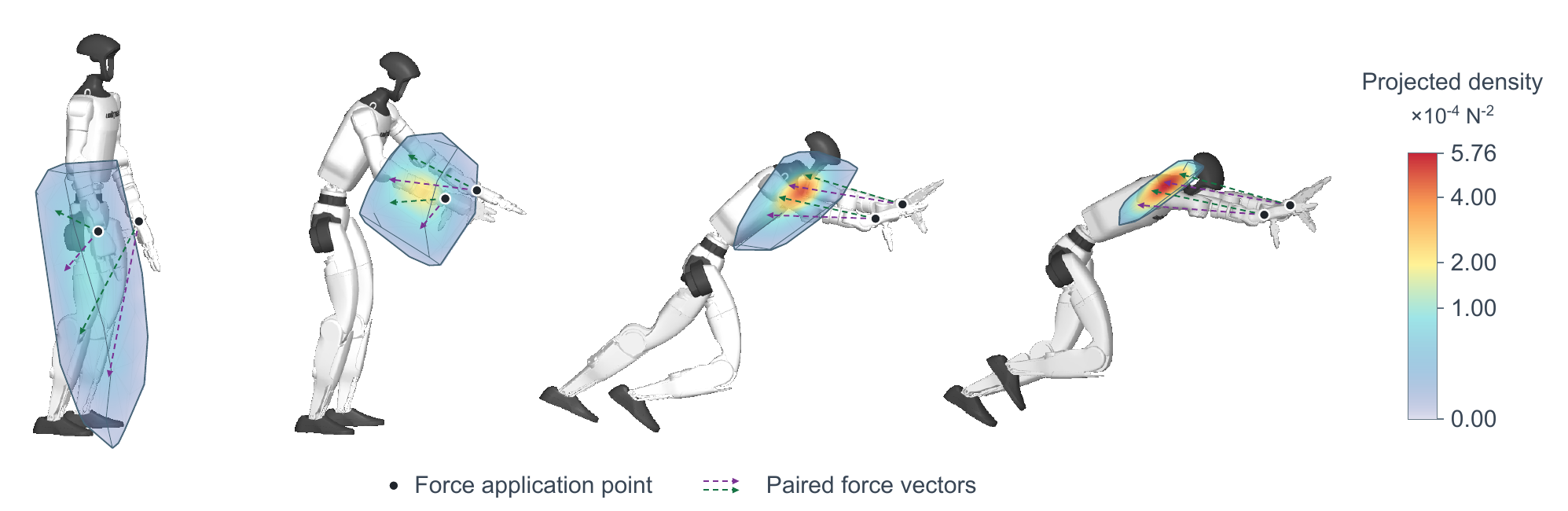}
  \caption{Convex hulls enclose sampled resultant hand forces at each robot pose. The shared colorbar indicates projected sample density, increasing from cool to warm colors.}
  \label{fig:augmentation-examples}
\end{figure*}

Abrupt velocity changes near joint limits in retargeted trajectories can produce spikes in momentum rates (Fig.~\ref{fig:joint-limit-spikes}). For joint $j$ at source frame $k$, let $q_{j,k}$ be its angle, $q_j^{\min}$ and $q_j^{\max}$ its limits, and $\varepsilon_j\ge0$ an angular margin. We record an event whenever the joint angle either enters or leaves the limit neighborhood, defined by $q_{j,k}\le q_j^{\min}+\varepsilon_j$ or $q_{j,k}\ge q_j^{\max}-\varepsilon_j$. The event-frame set $\mathcal{E}$ collects these transitions across all joints.

Let $\bm{h}_k=[\bm{p}_k^\top,\bm{L}_{c,k}^\top]^\top$ collect the raw linear and angular momenta. At the source motion frame rate, short- and long-window Savitzky--Golay smoothing yields baseline and candidate estimates, respectively. The short and long windows are symmetric about the current frame and contain $w_s$ and $w_\ell$ samples, respectively, with $w_s<w_\ell$. Within each window, a polynomial of degree $d_w$ is fitted to $w$ samples, with $d_w+1\le w$. The resulting Savitzky--Golay smoothing weights are denoted by $c_r^{(w,d_w)}$. For frames with complete filter windows, filtering and blending are written as
\begin{equation}
\label{eq:momentum-filter}
\begin{aligned}
\bm{h}_k^{(w)}
&=\mathcal{S}_{w,d_w}[\bm{h}]_k
=\sum_{r=-m_w}^{m_w}c_r^{(w,d_w)}\bm{h}_{k+r},\\
m_w&=\frac{w-1}{2},\quad w\in\{w_s,w_\ell\},\\
\widetilde{\bm{h}}_k
&=(1-\alpha_k)\bm{h}_k^{(w_s)}+\alpha_k\bm{h}_k^{(w_\ell)}.
\end{aligned}
\end{equation}
Here, $\mathcal{S}_{w,d_w}$ performs local polynomial least-squares smoothing on each momentum component. 
The smooth temporal weight $\alpha_k\in[0,1]$ is determined by the event-frame set $\mathcal{E}$, \emph{i.e.} zero outside the event neighborhoods and greater values to the long-window estimate near events.
We then differentiate the blended momenta before extracting force sampling nodes. This procedure corrects the momentum references used for force analysis while preserving the reference poses and contact geometry.

\subsection{Temporally Coupled Feasible Force Sampling}
\label{sec:generation}

Using the corrected momentum rates from Sec.~\ref{sec:limit-filter} and the framework in Sec.~\ref{sec:momentum}, we construct the feasible bimanual force set $\mathcal F_t$ at each sampling node. To suppress abrupt force changes, we couple adjacent nodes through temporal bounds. Let $t=1,\ldots,T$ index the sampling nodes, with $\Delta\bm f_{s,t}=\bm f_{s,t}-\bm f_{s,t-1}$, $\bm{f}_{h,t}=[\bm{f}_{L,t}^\top,\bm{f}_{R,t}^\top]^\top\in\mathbb{R}^6$, and $\Delta\bm f_{h,t}=\bm f_{h,t}-\bm f_{h,t-1}$. We impose
\begin{equation}
\begin{gathered}
\bm f_{h,t}\in\mathcal F_t,\qquad t=1,\ldots,T,\\
\|\Delta\bm f_{h,t}\|_\infty\leq\delta,\qquad t=2,\ldots,T,\\
\|\Delta\bm f_{L,t}+\Delta\bm f_{R,t}\|_\infty
\leq\delta_{\mathrm{net}},\qquad t=2,\ldots,T.
\end{gathered}
\label{eq:trajectory-set}
\end{equation}
Here, $\delta=\min(r_{\max}\Delta t,\Delta f_{\max})$, where $\Delta t$ is the sampling interval, $r_{\max}$ is the force rate limit, and $\Delta f_{\max}$ is the per-step change limit. The bound $\delta_{\mathrm{net}}$ limits the componentwise change in the resultant bimanual force. These constraints define a convex feasible region for the force sequence.

To generate diverse force trajectories, we first obtain a feasible initial trajectory using a sequence linear program (LP), then refine it within the same feasible region through conditional Hit-and-Run~\cite{ref:hitandrun} sampling guided by a cost function.
At node $t$, we fix the hand forces at all other nodes and choose a random unit direction $\bm d$ in the admissible bimanual force subspace. Two LPs separately minimize and maximize the signed step $\lambda$ subject to the node and adjacent temporal constraints, yielding the feasible interval $[a_t,b_t]$. We sample and update a force trajectory as
\begin{equation}
\begin{aligned}
\bm f_{h,t}^{\mathrm{new}}
&=\bm f_{h,t}+\lambda\bm d,\qquad\lambda\sim\rho_t,\\
\rho_t(\lambda)
&=\frac{e^{-C_t(\lambda)}}
{\int_{a_t}^{b_t}e^{-C_t(\xi)}\,d\xi},
\qquad\lambda\in[a_t,b_t].
\end{aligned}
\label{eq:hit-and-run}
\end{equation}
The sampling cost combines temporal force smoothness and a ground-reaction penalty as
\begin{equation}
C_t(\lambda)
=0.02\sum_{j\in\mathcal N_t}
\|\bm f_{h,t}+\lambda\bm d-\bm f_{h,j}\|_2^2 + 0.0016E_{g,t}(\lambda),
\label{eq:sampling-cost}
\end{equation}
where $\mathcal N_t=\{t-1,t+1\}\cap\{1,\ldots,T\}$ contains the adjacent nodes, and the ground-reaction penalty is
\begin{equation}
\begin{aligned}
&E_{g,t}(\lambda)
=s_t\left[
\max\left(0,\ell_t-\bm u_t^\top\bm F_{g,t}(\lambda)\right)
\right]^2,\\
&\ell_t
=\min\left(0,\bm u_t^\top\dot{\widetilde{\bm p}}_t\right),
s_t
=\operatorname{clip}\!\left(\frac{v_{f,t}-0.02}{0.10-0.02},0,1\right).
\end{aligned}
\label{eq:ground-reaction-penalty}
\end{equation}
Here, $\bm F_{g,t}$ is the resultant ground reaction force, $\bm u_t$ is the direction of the smoothed horizontal root velocity, and $v_{f,t}$ is the smoothed horizontal speed of the mean foot position. 
The corrected linear momentum rate $\dot{\widetilde{\bm p}}_t$ determines the braking allowance $\ell_t$. This term discourages excessive ground braking, and favors active motion while allowing the deceleration required by the reference motion. These costs bias sampling without changing the feasible region.

We approximate $\rho_t$ by a piecewise-linear density on 129 uniformly spaced points and sample by inverting its cumulative distribution function. Repeating initialization and stochastic refinement produces diverse force trajectories. Fig.~\ref{fig:augmentation-examples} shows sampled resultant hand forces at different phases of the reference motion.

\begin{figure}[!t]
  \centering
  \includegraphics[width=0.95\columnwidth]{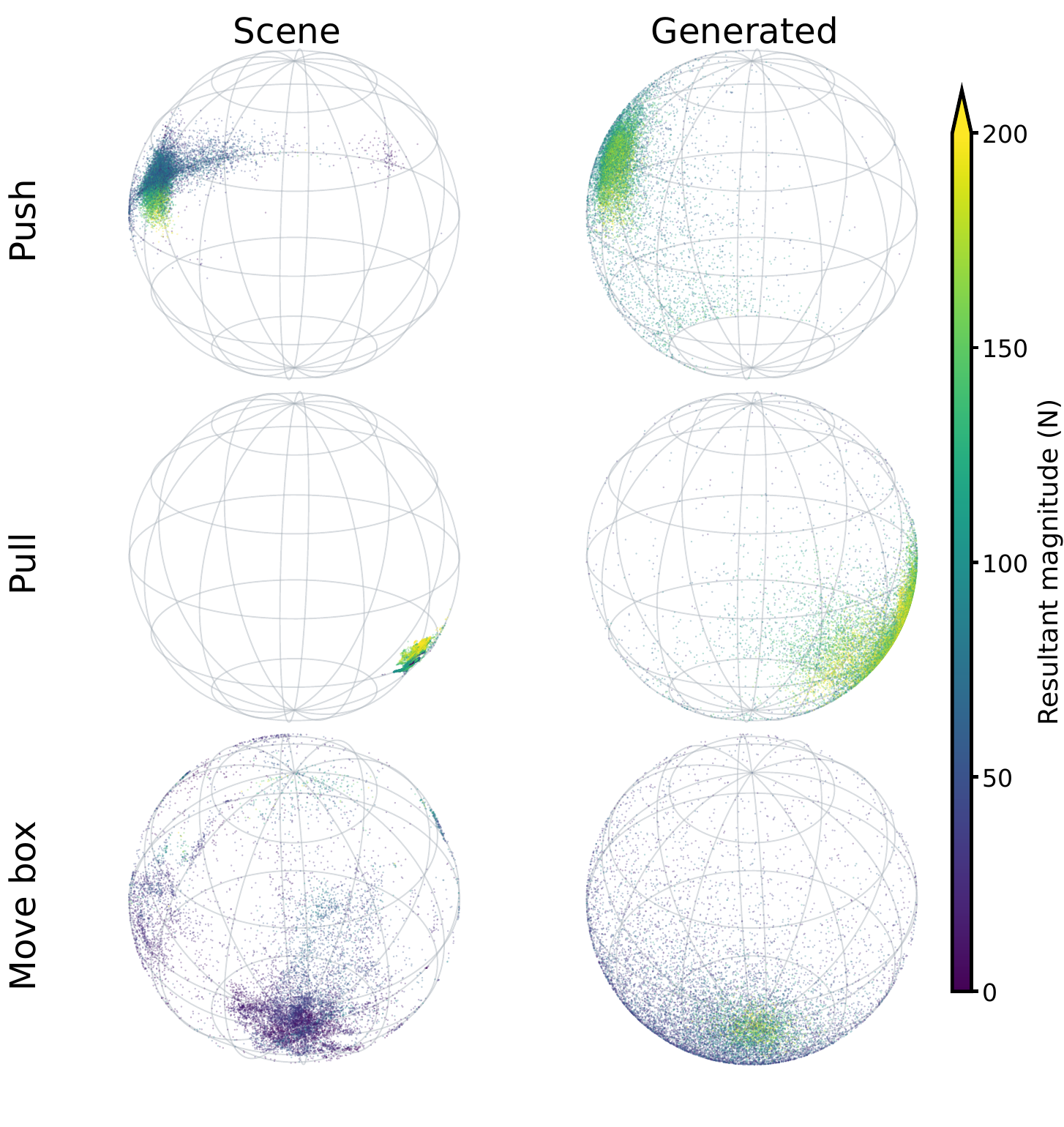}
  \caption{Scene-derived and generated resultant-force directions on the unit sphere, colored by force magnitude (saturated above 200~N).}
  \label{fig:force-distribution}
\end{figure}

\subsection{Reinforcement Learning with Generated Loads}
\label{sec:training}

We build our motion imitation training on \href{https://github.com/unitreerobotics/unitree_rl_mjlab}{Unitree RL Mjlab}. The generated force trajectories are paired with reference motions by phase. During training, the interpolated forces are applied to both hands, enabling the policy to adapt to varying loads while tracking the same reference motion.

We retain the reward design and actor observations of the original project, and augment the critic observations with the forces actually applied to both hands. In addition to the original domain randomization, we add Gaussian noise with a standard deviation of $5\,\mathrm{N}$ to the generated force trajectories.

\begin{table*}[!t]
  \vspace*{10pt}
  \centering
  \caption{Scene-force coverage versus number of generated trajectories}
  \label{tab:force-coverage}
  \small
  \renewcommand{\arraystretch}{1.12}
  \begin{tabular*}{\textwidth}{@{\extracolsep{\fill}}r*{9}{r}@{}}
    \toprule
     Trajectories & \multicolumn{3}{c}{Push} & \multicolumn{3}{c}{Pull} & \multicolumn{3}{c}{Move box} \\
    \cmidrule(lr){2-4}\cmidrule(lr){5-7}\cmidrule(l){8-10}
     Tolerance $\delta$ (N) & 5 & 10 & 20 & 5 & 10 & 20 & 5 & 10 & 20 \\
    \midrule
    100 & 94.56 & 99.23 & 99.89 & 55.00 & 87.03 & 95.39 & 86.83 & 94.44 & 96.99 \\
    1,000 & 99.40 & 99.88 & 99.94 & 88.42 & 95.99 & 99.14 & 94.77 & 97.00 & 98.21 \\
    2,000 & 99.71 & 99.90 & 99.94 & 91.56 & 97.77 & 99.42 & 95.73 & 97.42 & 98.47 \\
    \textbf{3,000} & \textbf{99.78} & \textbf{99.91} & \textbf{99.95} & \textbf{93.02} & \textbf{98.51} & \textbf{99.55} & \textbf{96.12} & \textbf{97.66} & \textbf{98.60} \\
    \bottomrule
  \end{tabular*}
  \par\smallskip
  \begin{minipage}{\textwidth}\footnotesize
  Coverage values are reported in percentage. $\delta$ denotes the Euclidean-distance tolerance in three-dimensional resultant-force space. Entries report expected coverage of random complete-trajectory subsets; Push/Pull use stratified difference estimates. The 3,000-trajectory row uses all retained scene points and is the full-pool reference.
  \end{minipage}
\end{table*}

\begin{figure}[!t]
  \centering
  \includegraphics[width=0.95\columnwidth]{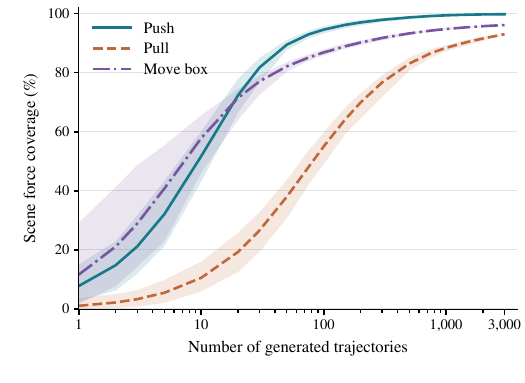}
  \caption{Scene-force coverage versus number of sampled force trajectories.}
  \label{fig:coverage-budget}
\end{figure}

\section{Experiments}
\label{sec:experiments}

We evaluate the generated motion--force data in terms of scene-force coverage and downstream utility for policy learning. We first compare the generated resultant-force distributions with interaction forces calculated from object-contact simulation, then evaluate policies trained with these data under varied loads, and finally deploy the policies on hardware for real object interactions.

\subsection{Comparison with Scene-Derived Interaction Forces}
\label{sec:force-distribution}

We compare pooled resultant-force distributions for Push, Pull, and Move box. We record 3,000 hand-force trajectories per task from scene-based policy rollouts with simulated robot--object contact, while each generated collection using the proposed method also contains 3,000 hand-force trajectories. For the distribution comparison, we express the hand forces defined in Sec.~\ref{sec:momentum} in an initial-heading-aligned forward--left--up frame and omit the time index. Their resultant is $\bm{F}=\bm{f}_L+\bm{f}_R$.

For the scene-derived data, box masses are 30--100~kg (Push), 120, 150, 180, and 200~kg (Pull), and 0.1, 1, 2, 3, 4, and 5~kg (Move box). Push uses simulated box-on-hand reaction forces. Pull uses the native rope tension multiplied by the unit vector from each palm to its box anchor. For Move box, the force assigned to each hand sums the object-contact forces on its palm and wrist.

Fig.~\ref{fig:force-distribution} compares the recorded and generated distributions using 12,000 randomly sampled points per panel. Directions are projected as $\bm{F}/\|\bm{F}\|$, with color indicating the original force magnitude. The generated samples occupy the main directional regions observed in the recorded data.

\begin{figure*}[!t]
  \vspace*{10pt}
  \centering
  \includegraphics[width=0.9\textwidth]{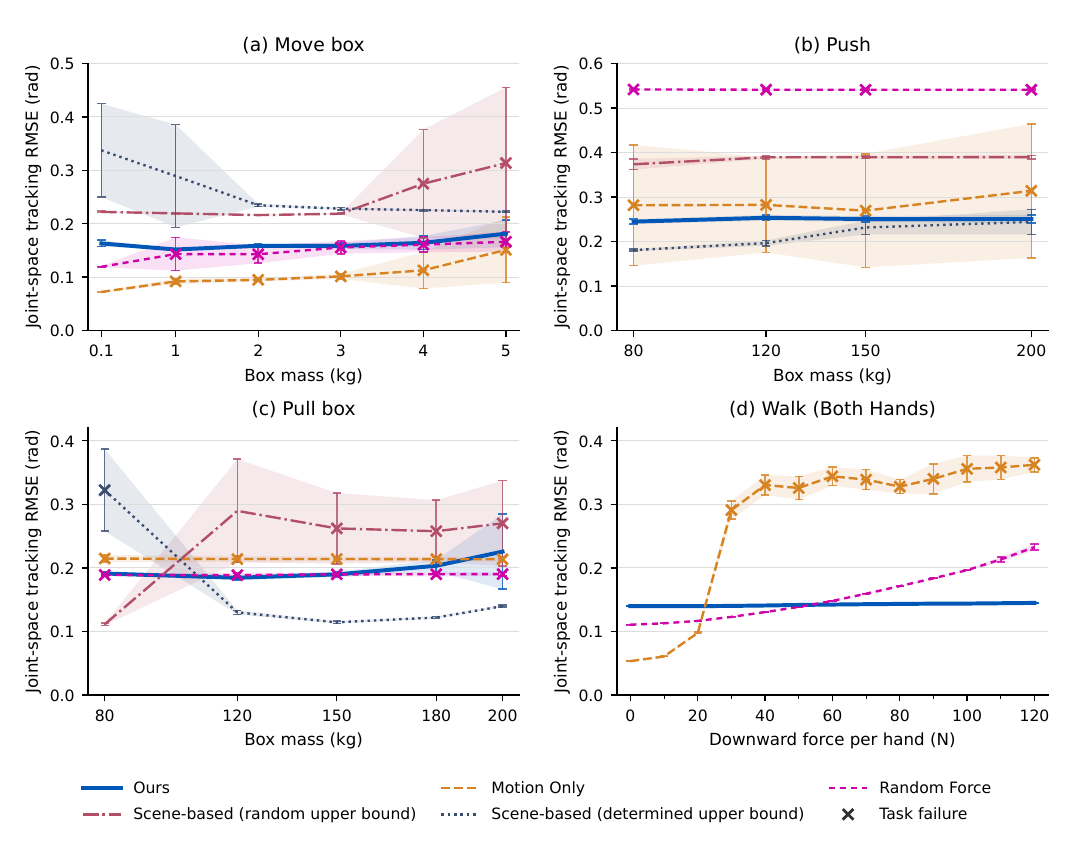}
  \caption{Whole-body joint-angle RMSE (29 DoF; mean $\pm$ sample SD over 20 trials). Crosses indicate conditions in which all 20 trials fail. Loads are box mass (a--c) and total downward force across both hands (d).}
  \label{fig:tracking-curves}
\end{figure*}

\paragraph{Coverage of scene-derived forces}

We quantify coverage for Push, Pull, and Move box using the pooled resultant samples $\{\bm{s}_i\}_{i=1}^{N_{\mathrm{s}}}$ from scene simulation and $\{\bm{g}_j\}_{j=1}^{N_{\mathrm{g}}}$ from generation. We pool all retained time samples across trajectories, with each scene observation contributing equally. Both collections retain $\|\bm{F}\|\geq5$~N. For the analysis, we exclude force samples before interaction begins and retain only data within the interaction phase.

For each scene sample, we compute its nearest generated resultant in three-dimensional force space:
\begin{equation}
\begin{aligned}
d_i &= \min_{1\leq j\leq N_{\mathrm{g}}}\|\bm{s}_i-\bm{g}_j\|_2,\\
C(\delta) &= \frac{100}{N_{\mathrm{s}}}\sum_{i=1}^{N_{\mathrm{s}}}\mathbf{1}\{d_i\leq\delta\}.
\end{aligned}
\label{eq:force-coverage}
\end{equation}
Here, $\mathbf{1}\{\cdot\}$ is the indicator function. The quantity $C(\delta)$ is the percentage of scene samples covered, and $\delta$ is the force-vector matching tolerance in newtons, distinct from the 5~N magnitude cutoff. Distances are computed from the unnormalized three-dimensional force vectors in newtons.


\paragraph{Coverage versus generated data volume}
We vary the number $m$ of complete generated trajectories uniformly drawn without replacement from each fixed pool of $M=3{,}000$ trajectories. Let $k_i(\delta)$ count the distinct trajectories containing at least one retained force node within distance $\delta$ of scene point $\bm{s}_i$. Its probability of being covered is
\begin{equation}
  p_i(m,\delta)=1-\frac{C_{M-k_i(\delta)}^{m}}{C_M^{m}},
  \label{eq:budget-coverage}
\end{equation}
where $C_n^m$ denotes the number of ways to choose $m$ elements from $n$ elements.

Move box uses all 24,017 retained scene points. Push and Pull use 100,000 load-stratified scene points per task, with approximately equal allocation across strata and weights proportional to their original retained frame counts. We subtract the panel-estimated coverage loss at each budget from the exact full-pool coverage. These difference estimates are not clipped; their maximum estimated standard error from scene-panel sampling is below 0.10 percentage points. Shading shows pointwise central 95\% ranges from 100 nested-subset realizations and excludes scene-panel sampling error.

Figure~\ref{fig:coverage-budget} and Table~\ref{tab:force-coverage} show increasing scene-force coverage with more generated trajectories, reaching 99.78\%, 93.02\%, and 96.12\% for Push, Pull, and Move box, respectively, at a 5~N tolerance with 3,000 trajectories per task.

\subsection{Simulation Tracking under Varied Loads}

\begin{figure*}[t]
  \vspace*{10pt}
  \centering
  \includegraphics[width=0.95\textwidth]{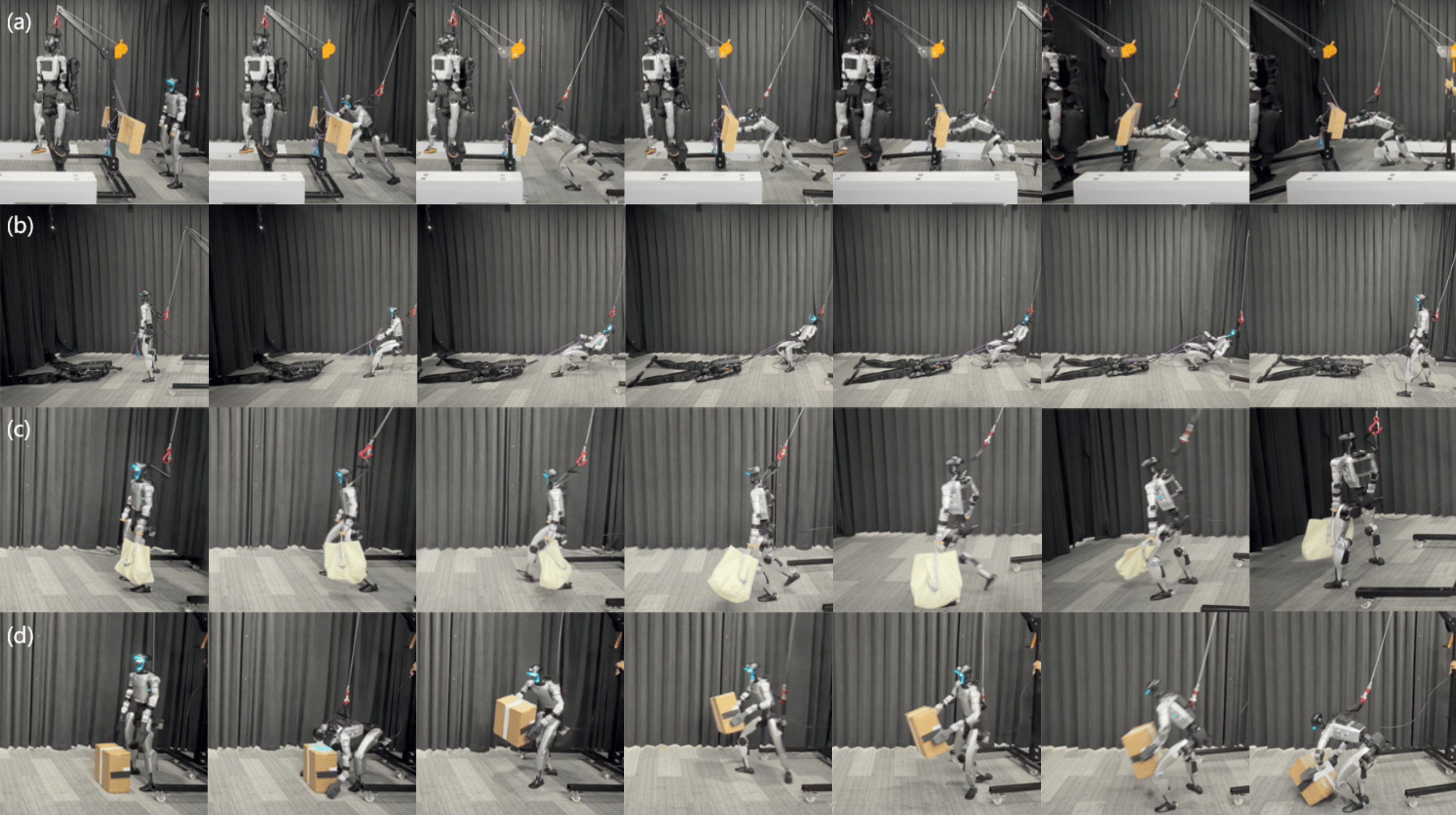}
  \caption{Representative hardware execution sequences on the G1 humanoid: (a) pushing, (b) pulling, (c) walking with hand-held loads, and (d) carrying a box using bimanual clamping. Frames progress from left to right.}
  \label{fig:hardware}
\end{figure*}

We train one policy per reference motion. Within each task, all methods use identical training iteration counts, reward terms and weights, observation configurations, and hyperparameters, differing only in training loads. 
Forces are randomly and independently resampled for each hand at 10~Hz,
drawing world-frame directions uniformly on the unit sphere and magnitudes uniformly from $[0,F_{\max}]$, with cubic smoothstep interpolation between targets. The task-specific $F_{\max}$ is determined from generated force data. Ours uses the generated motion--force pairs. Scene-based policies explicitly model interaction objects and use either a randomly selected mass upper bound (\emph{random upper bound}) or mass ranges determined from generated forces and the corresponding physical scene (\emph{determined upper bound}): 70--150~kg for Push, 80--150~kg for Pull, and 0.1--5~kg for Move box. This comparison evaluates data-guided object-mass selection.

The evaluation covers Move box, Push, Pull, and Walk. The tested box masses are $\{0.1,1,2,3,4,5\}$~kg for Move box, $\{80,120,150,200\}$~kg for Push, and $\{80,120,150,180,200\}$~kg for Pull. For Walk, we simulate the interaction forces of carrying hand-held objects by directly applying downward forces to both hands and compare Ours with Motion Only and Random Force. The scene-based baselines are evaluated only for Push, Pull, and Move box.

Tracking accuracy is evaluated using whole-body joint-angle RMSE. For trial $i$, the error is
\begin{equation}
e_i = \sqrt{\frac{1}{J T_i}\sum_{t=1}^{T_i}\sum_{j=1}^{J}\left(q_{i,t,j}-q_j^{\mathrm{ref}}(\phi_{i,t})\right)^2},
\label{eq:eval-joint-rmse}
\end{equation}
where $J=29$, $T_i$ is the number of evaluated frames, $q_{i,t,j}$ is the measured joint angle, and $q_j^{\mathrm{ref}}(\phi_{i,t})$ is the reference joint angle at the corresponding motion phase. All 29 joints have equal weight; floating-base position and orientation are excluded. Errors are reported in radians. Evaluation samples are collected at 50~Hz over the reference-motion window, excluding the final 2~s hold.

Each policy--load condition is evaluated in 20 trials. Fig.~\ref{fig:tracking-curves} presents the mean and sample standard deviation of the RMSE values from trials. The statistics include all trials, even those failed ones; after a fall, joint errors continue to be accumulated until the reference-motion window ends.

Task success requires effective task execution without falling: Push and Pull must move the object by at least 10~cm, Move box must retain the object throughout carrying, and Walk must complete the reference motion under the applied load. A cross ($\times$) marks a policy--load condition in which all 20 trials fail. Joint-angle RMSE and these task outcomes together describe tracking accuracy and effective interaction.

Across all four tasks, a single policy per task succeeds in all 20 trials at every tested load while maintaining reference-motion tracking. Joint-angle RMSE varies modestly for Move box and Pull, with slight increases at heavier loads, and remains relatively stable for Push and for Walk under a total downward force of $0$--$120$~N across both hands.

As shown in Fig.~\ref{fig:tracking-curves}, selecting object-mass ranges using our generated force data reduces tracking errors for Push and most tested Pull loads compared with randomly selecting the mass upper bound. Although explicit object modeling can provide realistic interaction forces, it does not by itself identify the interaction-load range compatible with a given reference motion and the robot's capabilities. This highlights the importance of characterizing motion-dependent interaction capabilities to guide training-load selection, even when interaction objects are explicitly modeled.

\subsection{Zero-Shot Deployment on Hardware}

We deploy the trained policies zero-shot on a 35~kg G1 humanoid for pushing, pulling, walking with hand-held loads, and carrying (Fig.~\ref{fig:hardware}).

Each task uses a single policy across the tested loads. The pushing policy moves a $22\,\mathrm{kg}$ support rig carrying a $35\,\mathrm{kg}$ G1, a $73\,\mathrm{kg}$ H1, or both. The pulling policy handles an H1 placed on the ground or a support rig carrying one or two H1 robots. The carrying policy handles $0.1$--$4\,\mathrm{kg}$ boxes, and the walking policy accommodates unilateral hand-held loads up to $5\,\mathrm{kg}$ and bimanual loads totaling up to $10\,\mathrm{kg}$.

\section{Conclusion}
We presented motion--force augmentation that combines reference-motion momentum analysis, hand-load constraints, and temporally coupled sampling without explicit object scenes. With 3,000 trajectories per task, generated resultants cover 99.78\%, 93.02\%, and 96.12\% of retained scene samples for Push, Pull, and Move box, respectively, at a 5~N force-vector tolerance. Simulation and hardware experiments validate the utility of the generated motion--force data for policy learning: a single policy per task tracks reference motions and performs pushing, pulling, walking with one-hand or bimanual carrying across varied loads.


\end{document}